\documentclass[10pt,twocolumn,letterpaper]{article}

\usepackage[pagenumbers]{cvpr}

\usepackage{multirow}
\usepackage{colortbl} %
\newcommand{\best}[1]{\cellcolor{gray!16}#1}
\newcommand{\secondbest}[1]{\cellcolor{gray!6}#1}
\newcommand{\ours}[1]{\textbf{#1}}
\usepackage{float} %
\usepackage[section]{placeins} %
\usepackage{stfloats} %
\usepackage{pifont}
\definecolor{markgreen}{RGB}{34,139,34}
\definecolor{markred}{RGB}{205,55,55}
\newcommand{\cmark}{\textcolor{markgreen}{\ding{51}}}
\newcommand{\xmark}{\textcolor{markred}{\ding{55}}}
\newcommand{\nmark}{\textcolor{gray}{--}}

\usepackage{amsmath,amssymb,bm}
\newcommand{\piL}{\pi^{\mathrm{L}}}
\newcommand{\piM}{\pi^{\mathrm{M}}}
\newcommand{\PT}{P_T}
\newcommand{\PS}{P_S}

\definecolor{cvprblue}{rgb}{0.21,0.49,0.74}
\usepackage[pagebackref,breaklinks,colorlinks,allcolors=cvprblue]{hyperref}
\usepackage[inline]{enumitem}

\newcommand{\sname}{EgoCo}

\title{EgoCo: From Egocentric Perception to Object-Centric Collaborative Carrying}

\author{Qixin Xiao \quad Zhengjie Xu \quad Ye Li \quad Haochen Liu \quad Stella X. Yu\\
University of Michigan, Ann Arbor\\
\url{https://chloeqxq.github.io/egoco/}
}

\begin{document}
\twocolumn[{
\renewcommand\twocolumn[1][]{#1}
\maketitle

\begin{center}
    \centering
    \vspace{-6mm}
    \includegraphics[width=\linewidth]{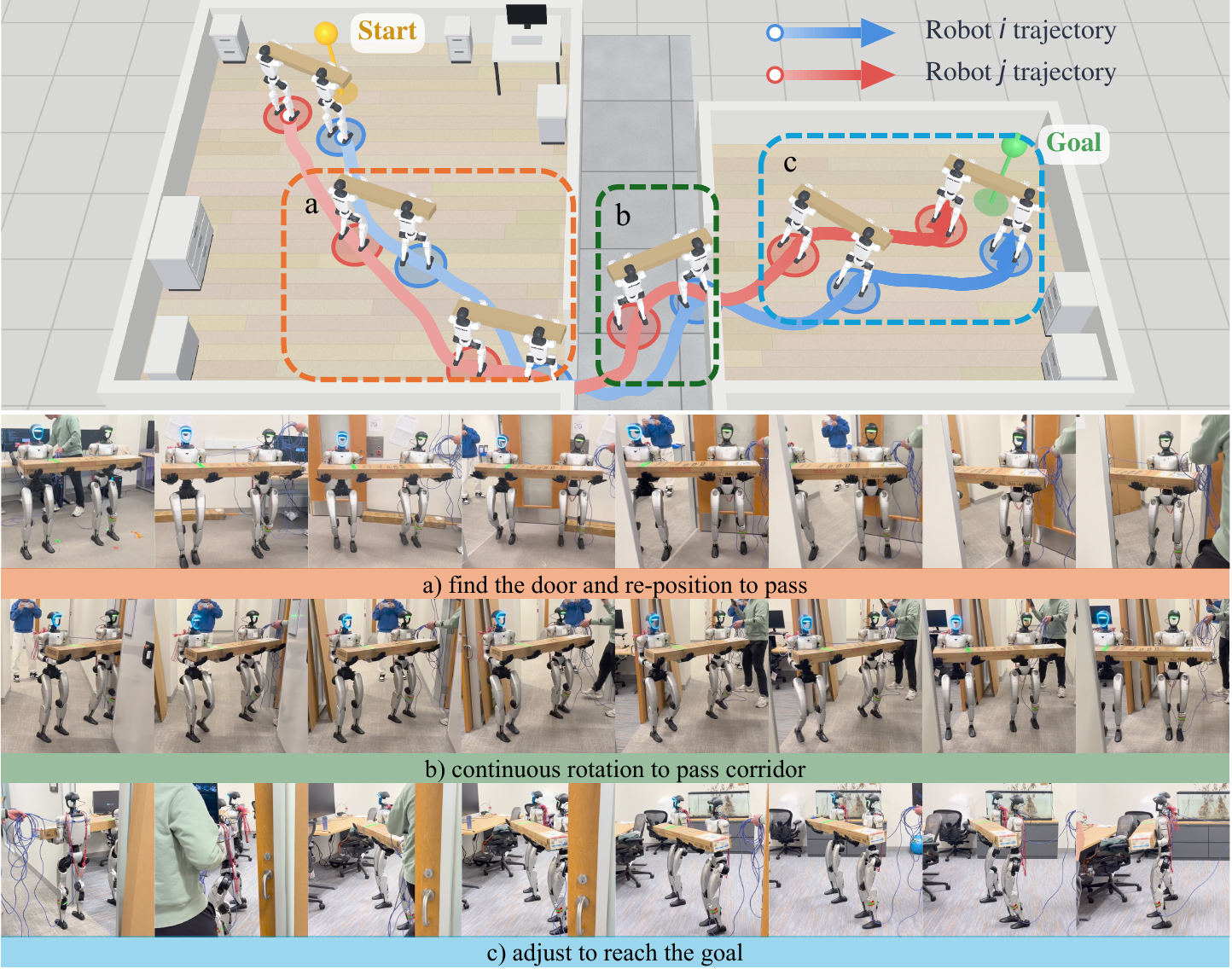}
    \vspace{-6mm}
    \captionof{figure}{\textbf{EgoCo can collaboratively carry a long and heavy box from one room to the other by on-board perception.} Our policy can be deployed zero-shot in a real scene with unstructured objects. \textbf{No MoCap or pre-built maps are used in deployment.}}
    \label{fig:teaser} 
\end{center}
}]

\begin{abstract}
Two humanoids carrying a long object through unfamiliar rooms must navigate narrow passages, coordinate their motions, and maintain stable support. Existing methods typically rely on external tracking or prescribed motion guidance. We propose EgoCo, a hierarchical framework that organizes navigation and coordination around the shared object using onboard LiDAR, proprioception, and inter-robot communication. A situation-centric planner selects object waypoints from egocentric perception through privileged imitation and reinforcement learning, without requiring a prior map or route. For coordination, Kinematic-Consensus RL combines object-motion proposals and uses rigid-body kinematics to derive compatible robot commands, with learned corrections for slippage and tracking errors. A low-level controller trained for carrying executes these commands while maintaining balance and steady load support. Experiments on 2,000 simulated routes across ten multi-room layouts, together with real-world deployment on two Unitree G1 humanoids, demonstrate the effectiveness of EgoCo without external tracking.
\end{abstract}

\vspace{-4mm}

\section{Introduction}
\label{sec:intro}

Two people carrying a long object from room to room do more than walk together. They must agree on where to go, keep the load steady, and maneuver through narrow doorways and corridors without collision. Achieving such collaboration for humanoid robots remains challenging.

We study autonomous collaborative carrying, where two humanoids transport a long object across multiple rooms to a goal in an unfamiliar indoor environment.
They must decide where to move the shared object next while keeping their whole-body motions compatible, using only onboard sensing and inter-robot communication, without external motion capture, a prior map, or a prescribed route.

This task presents three coupled challenges.
{\bf 1) Planning from egocentric perception.} Each robot sees only part of its surroundings, often obscured by the object and its partner. The team must navigate through doors and corridors while accounting for the space occupied by the partner and the object.
{\bf 2) Physical coordination.} Each robot's motion affects the object and its partner. Their motions must remain compatible despite noisy observations, imperfect control, and communication delays.
{\bf 3) Physical stability.} Each humanoid must walk, turn, and stop while supporting a shared large load. The object rests on the robots' hands, held by friction without active grasping or tactile feedback. Small changes in gait or posture can cause it to slip, tilt, or fall.

Existing methods address two sides of this problem, but rarely together.
{\bf 1)} Perceptive autonomy without collaboration. Egocentric perception enables individual humanoids to navigate complex environments~\cite{ben2026gallant,wang2025beamdojo}, but not while physically coupled to another robot through a shared object.
{\bf 2)} Physical collaboration with external guidance. 
Human--humanoid systems demonstrate cooperative carrying~\cite{agravante2019carrying,du2025cola,zhang2026halo}, but typically leave navigation to the human partner.
Multi-humanoid methods extend cooperative carrying to teams in simulation~\cite{gao2024coohoi,lionar2026teamhoi} and on real robots~\cite{lin2026cocarry,pandit2026multihumanoid,zhang2026c2c}, but typically depend on external support (e.g., motion capture) and follow prescribed motions or paths.
The missing capability is autonomous collaborative carrying that integrates perception-driven navigation with physically coordinated control.

Our key insight is to {\it extend object-centric control to both navigation and coordination using only onboard sensing}.
Prior object-centric methods~\cite{feng2025pushing,pandit2026multihumanoid} coordinate robots through a shared object, but rely on prescribed motions, known routes, or external state estimates.
For planning, we learn to handle recurring situations from egocentric perception
without a prior map or route.
For coordination, each robot proposes object motion from onboard estimates, and the robots agree on a shared command, using geometry for compatibility and learning to compensate for load dynamics, slippage, and tracking errors.

We propose \textbf{\sname}, which turns \underline{Ego}centric perception into object-centric \underline{Co}llaborative action (\cref{fig:pipeline}).
The shared object connects decisions from slower planning to faster control: where to move the object, how to coordinate the robots, and how to maintain stable support.
A planner first imitates a privileged teacher trained on reference routes in simulation, then improves through reinforcement learning (RL). It selects object waypoints from egocentric LiDAR, onboard state estimates, and the target pose.
For coordination, Kinematic-Consensus RL lets the robots exchange their estimated poses, arm loads, and proposed object motions. It averages the proposals and uses rigid-body kinematics to derive robot commands, with feedback correcting errors in spacing and orientation.
A low-level controller trained for carrying executes these commands, maintaining each robot's balance and steady hand support under load.
We make four main contributions.

{\bf 1) Situation-centric planning.} We learn to handle recurring navigation situations from egocentric perception, without motion capture, a prior map, or prescribed route.

{\bf 2) Kinematic-consensus coordination.} We derive compatible robot motions from a shared object command, with learned corrections for slippage and tracking errors.

{\bf 3) Full-stack autonomous collaboration.} We integrate planning, coordination, and low-level control using only onboard sensing and inter-robot communication, turning egocentric perceptions into coordinated object-centric action.

{\bf 4) Sim-to-real validation.} We evaluate \sname\ on 2{,}000 simulated carrying routes across 10 multi-room layouts and demonstrate real-world autonomous collaborative transport on two Unitree G1 robots without external support.
\section{Related Work}
\label{sec:related}

\noindent\textbf{Collaborative object transport.}
Jointly carrying an object has long been studied with model-based control~\cite{agravante2019carrying}, where a humanoid follows a human partner through the forces and visual cues transmitted by the object.
Learning-based methods have brought this task to full-size humanoids.
In human--humanoid carrying, the robot typically follows the human, who perceives the scene and decides where to go~\cite{du2025cola,bethala2025h2compact,zhang2026halo}.
Multi-humanoid transport removes the human, so the robots must supply the direction themselves.
Physics-based character methods learn cooperative carrying for simulated humanoids from ground-truth states~\cite{gao2024coohoi,lionar2026teamhoi}, and recent systems deploy two humanoids~\cite{lin2026cocarry,pandit2026multihumanoid,zhang2026c2c}, following earlier results on legged robots that transport or push a shared payload~\cite{pandit2024decmbc,feng2025pushing}.
As in \cref{tab:prior_work}, these real-world systems obtain the object and partner states from motion capture or external tracking, and are driven by a given motion command, reference path or known map.
EgoCo targets the remaining gap: every input is estimated onboard, and the path is found by the robots from egocentric LiDAR.

\begin{table}[t]
  \centering
  \caption{Comparison with prior human--humanoid and multi-humanoid object-transport systems. \textbf{Notably, we are the first to achieve both MoCap-free and map-free collaborative carrying.}}
  \vspace{-5pt}
  \label{tab:prior_work}
  \setlength{\tabcolsep}{3pt}
  \resizebox{\linewidth}{!}{%
  \begin{tabular}{lccccccc}
    \toprule
    Method & Hum. & Large obj. & MoCap-free & Map-free & Ego. & Dec. & Real \\
    \midrule
    CooHOI~\cite{gao2024coohoi} & \cmark & \cmark & \xmark & \cmark & \xmark & \cmark & \xmark \\
    TeamHOI~\cite{lionar2026teamhoi} & \cmark & \cmark & \xmark & \cmark & \xmark & \cmark & \xmark \\
    CoCarry~\cite{lin2026cocarry} & \cmark & \cmark & \nmark & \xmark & \xmark & \nmark & \cmark \\
    Pandit \etal~\cite{pandit2026multihumanoid} & \cmark & \cmark & \xmark & \xmark & \xmark & \cmark & \cmark \\
    C2C~\cite{zhang2026c2c} & \cmark & \cmark & \xmark & \xmark & \xmark & \cmark & \cmark \\
    HALO~\cite{zhang2026halo} & \cmark & \cmark & \xmark & \xmark & \xmark & \cmark & \cmark \\
    \midrule
    \textbf{EgoCo (Ours)} & \cmark & \cmark & \cmark & \cmark & \cmark & \cmark & \cmark \\
    \bottomrule
  \end{tabular}}
\vspace{-10pt}
\end{table}

\noindent\textbf{Multi-agent reinforcement learning for physical collaboration.}
Cooperative multi-agent RL commonly follows centralized training with decentralized execution~\cite{lowe2017maddpg,yu2022mappo}, with sequential-update variants for heterogeneous agents~\cite{kuba2022happo,zhong2024harl} and learned communication between agents~\cite{foerster2016communicate,sukhbaatar2016commnet}.
When the agents are robots coupled through a rigid object, coordination is not only a credit-assignment problem, as the agents' motions must satisfy the kinematics of the shared object at all times.
Prior work lets the policies discover this coupling from reward, resolves conflicting updates between agents at the gradient level~\cite{zhang2026halo,yu2020pcgrad}, or conditions decentralized policies on an object-level command~\cite{pandit2026multihumanoid,pandit2024decmbc}.
Our method instead builds the coupling into the action space. The agents act on the object, reach consensus on its motion, and a closed-form kinematic layer derives each robot's command.

\noindent\textbf{Humanoid loco-manipulation and whole-body control.}
Learned whole-body controllers now track velocity, posture and upper-body commands on real humanoids, and serve as the low level for teleoperation and loco-manipulation~\cite{cheng2024exbody,he2024omnih2o,lu2025mobiletelevision,ben2025homie,li2025amo}.
Most are trained without sustained external loads; force-adaptive and interaction-aware controllers address this for a single robot that pushes, pulls or carries~\cite{zhang2026falcon,zhang2026iowbc}.
Collaborative carrying adds requirements that these controllers do not target. Robots need accurate tracking of slow and lateral commands, stopping in balance, and hands that stay steady under a load shared with a partner.
Our low level is trained for these requirements and exposes the arm targets to the coordination policy.

\noindent\textbf{Egocentric perception for legged robots.}
Privileged teacher--student training~\cite{chen2019cheating,ross2011dagger} is the standard way to obtain legged policies that act on onboard exteroception, first for quadrupeds~\cite{lee2020quadrupedal,miki2022perceptive,kumar2021rma} and more recently for humanoids using depth or elevation maps~\cite{zhuang2024parkour,long2025pim,wang2025beamdojo} and LiDAR~\cite{wang2025omniperception,ben2026gallant}.
Perceptive humanoid--object interaction has so far been shown for a single robot~\cite{wang2025physhsi,lin2026prohoi}.
These works perceive terrain or obstacles from an unoccluded sensor on one robot.
In EgoCo the view is partly blocked by the carried object and the partner, and robots need to infer how to traverse through the space ahead with the object.
\section{EgoCo: Multi-Humanoid Collaboration}
\label{sec:method}

\begin{figure*}[t]
  \centering
  \includegraphics[width=\textwidth]{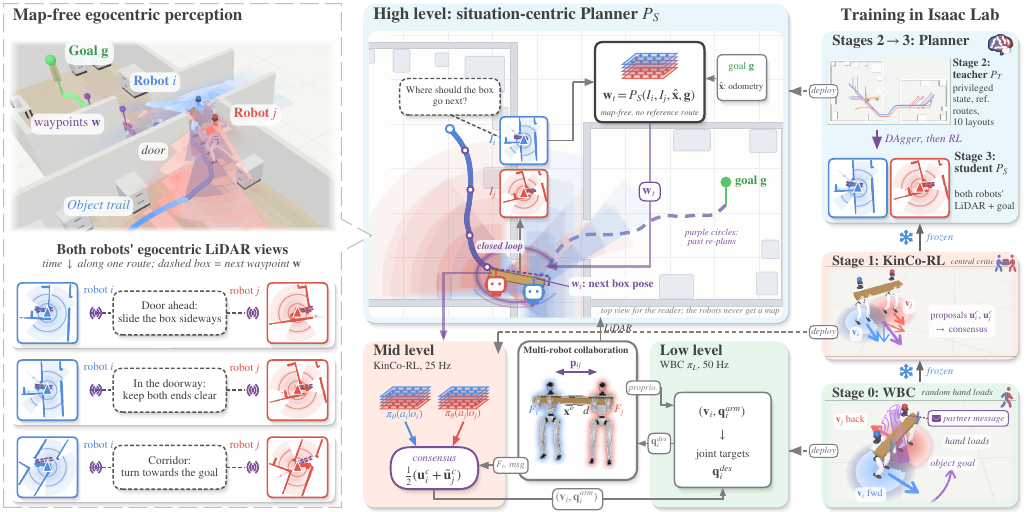}
  \caption{\textbf{Overview of EgoCo.}
  \emph{High level:} from the egocentric LiDAR of both robots accumulated in an occupancy grid, onboard estimates and the goal, the planner $\PS$ outputs the next waypoint of the carried object.
  \emph{Mid level:} on each robot, the KinCo-RL policy $\piM$ proposes an object-level motion command; the two proposals are averaged over the radio link, and a closed-form kinematic layer converts the agreed object motion into each robot's body velocity and hand shift.
  \emph{Low level:} the low-level controller $\piL$ tracks the body velocity while the arms hold the load.
  Dashed components (privileged teacher $\PT$, reference route, critics) exist only in training.}
  \vspace{-3mm}
  \label{fig:pipeline}
\end{figure*}

\subsection{Problem Setup and Overview}
\label{sec:overview}

\noindent\textbf{Task.}
Two humanoid robots $i \in \{1, 2\}$ transport one object of size $L \times H \times W$ on arms, with no mechanical attachment between the robots and the object.
Let $\bm{x}^o = (\bm{p}^o, \psi^o) \in SE(2)$ be the planar pose of the object and $\bm{x}_i = (\bm{p}_i, \psi_i)$ the pose of robot $i$.
Given a goal object pose $\bm{g} \in SE(2)$ in another room, robots bring the object to $\bm{g}$ through doors and corridors without touching obstacles, dropping the object, or breaking the carrying formation.

\noindent\textbf{Onboard information.}
We model the task as a decentralized partially observable Markov decision process.
At deployment each robot has access to (i) its proprioception (joint positions, velocities and torque estimates, and the IMU), (ii) its own LiDAR, from which it computes LiDAR-inertial odometry, and (iii) a short message and the latest LiDAR frame from its partner.
The goal $\bm{g}$ is the only task quantity that is given.
The object pose, the partner pose, the walls and the path are never provided. The team should estimate them onboard through perception using the LiDAR scan.
Simulator ground truth is used only by critics, rewards, termination checks and the privileged teacher, all of which are discarded after training.

\noindent\textbf{Hierarchy.}
Mapping LiDAR points directly to the joint targets of two humanoids is a long-horizon, contact-rich, multi-agent problem that we found impractical to learn end to end.
EgoCo therefore splits it into three levels with narrow interfaces (\cref{fig:pipeline}):
\begin{itemize}
  \item \textbf{Low level} $\piL$ (50\,Hz, \cref{sec:low}): a low-level controller that maps a body velocity command $\bm{v}_i = (v_{x}, v_{y}, \omega)_i$ and arm joint targets $\bm{q}^{\mathrm{arm}}_i$ to joint position targets.
  \item \textbf{Mid level} $\piM$ (25\,Hz, \cref{sec:mid}): an object-centric coordination policy that moves the object to a nearby waypoint $\bm{w} \in SE(2)$ while keeping it supported, centred and level. It outputs $(\bm{v}_i, \bm{q}^{\mathrm{arm}}_i)$ to control $\piL$.
  \item \textbf{High level} $\PS$ (2\,Hz, \cref{sec:high}): a local planner that outputs the next object waypoint $\bm{w}$ from both robots' egocentric LiDAR and the goal.
\end{itemize}
The levels are trained bottom-up with reinforcement learning in Isaac Lab~\cite{mittal2025isaaclab}, each on top of the frozen levels below it, so every level learns on the true closed-loop behaviour of the ones beneath it rather than on an idealized model.

\subsection{Low Level: Carry-Aware Controller}
\label{sec:low}

The low level $\piL$ walks the robot while its arms hold the load. The robot should place small, accurate steps so that they can adjust in time and to stay steady under the forces that the object and the partner exert on the arms.
We restrict the command to a planar body velocity $\bm{v}_i$ and arm joint targets $\bm{q}^{\mathrm{arm}}_i$, and train the controller for two properties that are crucial to our task. 
The policy drives the 15 leg and waist joints at 50\,Hz from proprioception only, while the 14 arm joints track $\bm{q}^{\mathrm{arm}}_i$ with joint PD control, so the mid level sets the holding posture directly.

\noindent\textbf{Small steps.}
The object rests on the hands by friction, so the robots should move slowly without swaying due to the gaits.
A controller trained mainly for walking at speed answers such commands poorly: below some speed it tends to stop stepping, and lateral and turning commands are tracked worst.
We shape the command distribution around this regime.
Most commands are slow omnidirectional walking, turning in place and standing, and the robot is required to step with enough foot clearance that a short step is still a clean step.
Commands are also zeroed abruptly during walking, so that the robot learns to stop in balance instead of taking a recovery step that would pull on the object.

\noindent\textbf{Random forces on the arms.}
While carrying, the forearms are held horizontally in front of the body, and the load acts on them at a long lever arm from the torso.
Without objects, random external forces are applied to both hands during training. We randomly assign a downward force on each hand for the weight of the object, a horizontal force common to both hands for the pull of the partner through the object, and a smaller independent force on each hand.
A palm-velocity reward further asks the hands to move like a rigid tray attached to the commanded body motion, which suppresses the sway and bobbing that would work the object off the hands.
The policy is trained with PPO~\cite{schulman2017ppo}, left--right mirror augmentation~\cite{mittal2024symmetry} and standard domain randomization, and is frozen for all subsequent stages.

\subsection{Mid Level: Object-Centric Coordination}
\label{sec:mid}

\begin{figure}[t]
  \centering
  \includegraphics[width=0.9\linewidth]{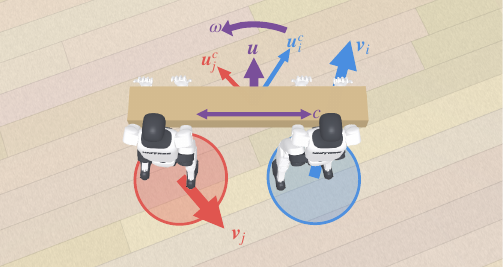}
  \caption{\textbf{Kinematic consensus.} Each robot proposes a motion of the object. The proposals are averaged, and each robot executes the body velocity that the agreed rigid-body motion induces at its own position, plus a hand shift along the object to keep it centered.}
  \label{fig:kinco}
  \vspace{-4mm}
\end{figure}

The mid level receives a goal waypoint $\bm{w}$ for the object to move.
The object rests on the hands by friction alone, so any disagreement between the two robots (in speed, direction or timing) shows up as the object sliding along the arms.
A standard multi-agent formulation, in which each robot outputs its own body velocity, has to discover from reward alone that the two velocities must be consistent.
Kinematic-Consensus RL (KinCo-RL) instead places this structure in the action space. Both robots act on the \emph{object}, agree on its motion, and a closed-form layer maps it back to robot commands (\cref{fig:kinco}).
What remains to be learned is how to move the object, not how to stay compatible with the partner.

\subsubsection{Object-Centric Action and Kinematic Consensus}
\label{sec:kinco_layer}

Each robot $i$ outputs a command $\bm{u}^c_i = (\bm{V}_i, \omega_i, c_i) \in \mathbb{R}^4$, 
where $\bm{V}_i \in \mathbb{R}^2$ is the desired linear velocity of the object in the object frame, $\omega_i$ its yaw rate, and $c_i$ a shift along the object's long axis that re-centers the object between robots.

\noindent\textbf{Consensus.}
The robots exchange their commands and each executes the average: $\bm{u} = (\bm{V}, \omega, c) = \tfrac{1}{2}\bigl(\bm{u}^c_i + \tilde{\bm{u}}^c_j\bigr)$. $\tilde{\bm{u}}^c_j$ is the most recent command received from the partner $j$.
Both robots thus execute the same object motion, even when their estimates, and hence their proposals, differ.

\noindent\textbf{Kinematic layer.}
Given $\bm{u}$, the body velocity of robot $i$ is the velocity that the rigid object motion induces at the robot's position, corrected by a formation feedback term:
\begin{align}
  \bm{v}^{xy}_i &= \bm{R}(\psi^o - \psi_i)\,\bm{V} + \omega\,\hat{\bm{z}} \times \bm{r}_i
                  + \tfrac{k_f}{2}\bigl(\bm{p}_{ij} - \bm{p}^{0}_{ij}\bigr), \label{eq:kin_v}\\
  \omega_i &= \omega + \tfrac{k_\psi}{2}\,\mathrm{wrap}(\psi_j - \psi_i). \label{eq:kin_w}
\end{align}
Here $\bm{R}(\cdot)$ is a planar rotation, $\bm{r}_i$ is the position of robot $i$ relative to the object centre, $\bm{p}_{ij}$ is the position of the partner relative to robot $i$, and $\bm{p}^0_{ij}$ is its value at the start of the carry, all expressed in the frame of robot $i$.
The first two terms of \cref{eq:kin_v} make the two robots move as two points of one rigid body, so a pure rotation of the object turns into the correct opposite translations of the robots without being learned.
The feedback terms remove the residual drift in spacing and relative heading; referring them to the formation at the start cancels constant offsets in the pose estimates.
The hand shift is realized by rotating both shoulder-yaw joints by $\delta = \arcsin(c^{\perp}_i / \ell)$, where $c^{\perp}_i$ is the component of $c$ along the lateral axis of robot $i$ and $\ell$ is the horizontal distance from the shoulder-yaw axis to the hand; the remaining arm joints hold the carrying posture.
All quantities in \cref{eq:kin_v,eq:kin_w} are computed from onboard estimates (\cref{sec:sim2real}).

\subsubsection{Residual Policy Learning}
\label{sec:residual}

\noindent\textbf{Prior and residual.}
For a waypoint with position error $\bm{e}_p$ and heading error $e_\psi$ in the estimated object frame, a proportional law gives a nominal object command
$\bar{\bm{u}} = \bigl(\mathrm{sat}(k_p \bm{e}_p, V_{\max}),\ \mathrm{sat}(k_\omega e_\psi, \omega_{\max}),\ 0\bigr)$. $\mathrm{sat}(\mathbf{v}, V)$ saturates the magnitude of vector $\mathbf{v}$ to at most $V$ while keeping the direction.
Through the kinematic layer, this prior already produces a coordinated motion towards the waypoint, but it ignores the dynamics of walking and of the friction contact.
The policy learns a residual~\cite{johannink2019residual,silver2018residual} on top of it:
\begin{equation}
  \bm{u}^c_i = \mathrm{clip}\bigl(\bar{\bm{u}}_i + \bm{a}_i\bigr), \qquad \bm{a}_i \sim \pi_\theta(\cdot \mid \bm{o}_i).
  \label{eq:residual}
\end{equation}
The residual lets the policy shift the hands when the object starts to slide, while exploration starts from a behavior that already keeps the object on the hands.

\noindent\textbf{Observation and parameter sharing.}
The actor input is estimated through onboard perception; more details are provided in \cref{sec:sim2real}.
Both robots share one actor $\pi_\theta$. We mirror the observation of the robot on one side of the object to the other and its action is mirrored back, so the policy solves a single canonical problem.
Training follows centralized training with decentralized execution~\cite{lowe2017maddpg,yu2022mappo}. 

\noindent\textbf{Self-perception of the object offset.}
The most common failure in carrying is the object sliding towards one end until a hand loses support.
With $F_i$ the load on the arms of robot $i$, measured as the summed magnitude of its shoulder-pitch and elbow torques and exchanged in the messages, the load ratio gives a first estimate given the length $L$ of the box
\begin{equation}
  \hat{d} = \kappa\,\frac{L}{2}\,\frac{F_1 - F_2}{F_1 + F_2},
  \label{eq:loadratio}
\end{equation}
with a calibration constant $\kappa$.
A small network $f_\phi$ refines it from a short history of arm loads, arm torques, arm joint positions and $\hat{d}$, and outputs the offset $d_i$ used in $\bm{o}_i$.
$f_\phi$ is trained as an auxiliary task alongside the policy.

\subsubsection{Training Objective}
\label{sec:kinco_obj}

KinCo-RL combines three terms:
\begin{equation}
  r = r_{\mathrm{task}} + \underbrace{\gamma\,\Phi(s') - \Phi(s)}_{\text{potential shaping}} - \underbrace{\textstyle\sum_{k} \lambda_k\, c_k(s)}_{\text{constraints}}.
  \label{eq:reward}
\end{equation}
$r_{\mathrm{task}}$ rewards progress of the task of carrying the object.
The potential $\Phi(s) = -\bigl(\alpha_d\,|d| + \alpha_s\,|e_s| + \alpha_\psi\,|e_{\psi}^{\mathrm{rel}}|\bigr)$
is built from the object offset $d$, the spacing error $e_s$ and the relative heading $e_{\psi}^{\mathrm{rel}}$ of the two robots.
As a potential-based shaping term~\cite{ng1999shaping}, it gives a dense signal towards a well-held object without changing the optimal policy.
The costs $c_k$ indicate violations of four carry constraints: spacing error, loss of hand support, object offset and relative heading beyond their tolerances.
Each constraint has a budget $\epsilon_k$ on its violation rate, and its multiplier is adapted by dual ascent~\cite{tessler2019rcpo,achiam2017cpo}, $\lambda_k \leftarrow \bigl[\lambda_k + \eta_\lambda\,(\hat{J}_{c_k} - \epsilon_k)\bigr]_{+}$, 
where $\hat{J}_{c_k}$ is a running average of $c_k$ over the current batch.
A constraint that is satisfied stops influencing the policy.
The policy is optimized with PPO~\cite{schulman2017ppo}.

Episodes mix single waypoints, sampled in any direction and heading with a curriculum, and long chains of consecutive waypoints, matching how the high level uses the policy.
More training details are provided in the Appendix.

\subsection{High Level: Situation-Centric Planning}
\label{sec:high}

The high level decides where the object should go next.
It outputs a waypoint $\bm{w}$ in the estimated object frame, which the mid level then tracks.
A new waypoint is issued when the current one is reached or expires.

We propose to learn the planner in two stages.
A privileged teacher first learns to carry the object along reference routes. Since mid level may track a perfect reference imperfectly which can cause collisions, we let the teacher learn to adjust accordingly.
The student is then given neither the route nor the map.
What it retains from the teacher is therefore not a path but the \emph{local} skill that every route is composed of: how to act in the situation visible in the current scan, such as approaching a door, aligning the object with it, or passing through.
We call this situation-centric planning.
Therefore, the student can be applied to an unseen environment with recurring components and structures (\cref{sec:supp_unseen}).

\subsubsection{Privileged Teacher}
\label{sec:teacher}

\noindent\textbf{Reference routes.}
For each training layout and each start--goal pair, a search over object poses in $SE(2)$ yields a reference route $\{\bm{x}^{\mathrm{ref}}_t\}$ that is collision-free for the footprint of the whole formation, \ie, the object and both robots.

\noindent\textbf{Teacher policy.}
The teacher $\PT$ observes the upcoming reference poses, the goal, the ground-truth poses and velocities of the object and the robots, the current waypoint, and the distance of each part of the box to the nearest wall or obstacle.
Its action is a correction $\Delta\bm{w}$ to the reference pose, so a zero action follows the route.
Blindly replaying the route fails.
The teacher learns with PPO where to deviate, re-aim or slow down so that the formation actually passes.
Its reward combines progress along the reference, a goal bonus, a failure penalty, and penalties on unsafe behaviors.

\noindent\textbf{Situation curriculum.}
Full routes are long, and most of their length is easy.
We split every route into segments and track the failure rate of each.
All training episodes start shortly before a segment sampled in proportion to its failure rate and last only long enough to pass it.
The failure penalty is also scaled with the failure rate of the segment.
Training thereby concentrates on the hard situations, door passages and turns, and covers them from many approach poses.

\subsubsection{Egocentric Student}
\label{sec:student}

The student $\PS$ replaces the teacher's privileged inputs with what the robots can measure.
It never sees the reference route.
Its inputs are an egocentric occupancy grid $\bm{M}$, the goal $\bm{g}$ relative to the estimated object pose, the estimated object velocity, the estimated poses of both robots, and the current waypoint with its age.
A CNN embeds $\bm{M}$, and an MLP maps the embedding and the vector inputs to the waypoint $\bm{w}$.

\noindent\textbf{Egocentric LiDAR.}
\label{sec:lidar}
The student sees the scene through a head-mounted Livox MID-360.
While carrying, a large part of its field of view is blocked by the robot's own head and arms, the object and the partner.
Our GPU ray caster uses the real mounting pose and the manufacturer's scan pattern, casts each frame against the environment and more importantly the link meshes of both robots, and applies the range noise and minimum range of the sensor.
Each frame is expressed in a gravity-aligned, robot-centred frame using only the IMU and the waist joint angles.
A single frame misses walls and door frames that are hidden by the partner or the object or lie outside the field of view.
The student therefore receives an occupancy grid $\bm{M} \in \mathbb{R}^{3 \times 96 \times 96}$ with occupied, free and unknown cells over 8\,m $\times$ 8\,m around the robot.
At every decision the previous grid is moved by the estimated motion of the robot, decayed, and combined with the current frames of both robots, where the partner's frame is placed with the pose it sends (\cref{sec:supp_localmap}).

\noindent\textbf{Distillation.}
The student is trained in two stages.
It first imitates the teacher with DAgger~\cite{ross2011dagger}.
Imitation cannot be exact, because the teacher's labels depend on a route that the student cannot observe, so this stage only serves as a warm-up.
The student is then trained with PPO, with the same situation curriculum and a privileged critic initialized from the teacher.

\subsection{Sim-to-Real Transfer}
\label{sec:sim2real}

No level of EgoCo takes ground-truth state as input.
The transfer to the real robots then rests on computing the same estimates onboard and on training with their errors.

\noindent\textbf{Onboard state estimation.}
Each robot runs LiDAR-inertial odometry (FAST-LIO2~\cite{xu2022fastlio2}) using onboard perception, which gives its planar pose.
The two odometry frames are aligned without external tracking, as we start from a known side-by-side formation.
An error in the initial placement becomes a constant offset between the two frames, which the formation feedback of \cref{eq:kin_v} is designed to tolerate.
Each robot computes the object pose from its own pose, the partner's pose and the known geometry of the support points, and obtains the object offset along the arms.

\noindent\textbf{Communication.}
At every mid-level step each robot broadcasts a message of ten scalars: its pose in the shared frame, its arm load, its object command $\bm{u}^c_i$, a stop flag and a run identifier.
At every high-level decision it also sends its latest LiDAR frame, which the partner adds to its occupancy grid.
If the link stays silent beyond a timeout, or an estimate leaves its valid range, the robot stops and raises the stop flag, so its partner stops on the next step.

\noindent\textbf{Training with estimation errors.}
In simulation, every policy input is produced by the same estimation pipeline as on the robot, and we inject errors modelled on the real system. More details are provided in the Appendix.
\section{Experiments}
\label{sec:exp}

We evaluate EgoCo in simulation on full-route collaborative carrying across multiple scene layouts (\cref{sec:main_results}), study the contribution of its components (\cref{sec:ablation}), and deploy it on two real Unitree G1 humanoids (\cref{sec:real}).

\begin{figure}[t]
  \centering
  \includegraphics[width=\linewidth]{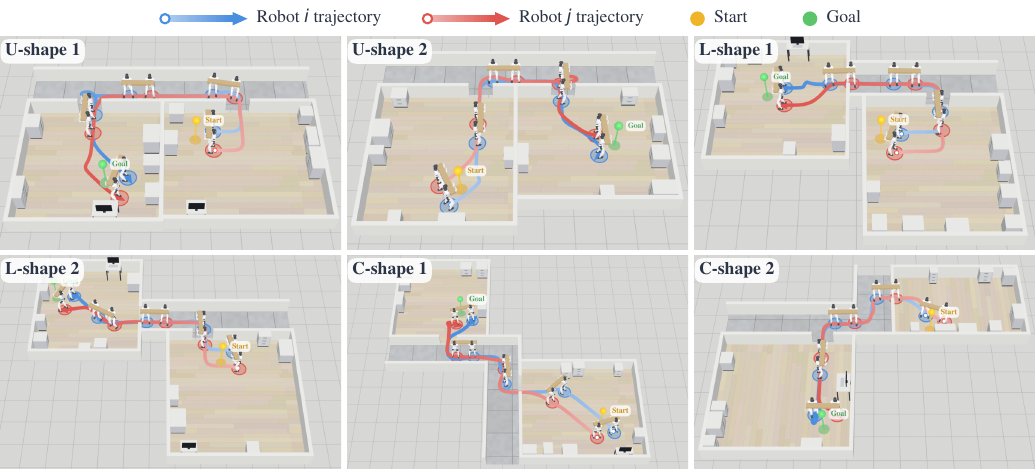}
  \caption{\textbf{Multi-room layouts.} The U-Shape, L-Shape and C-Shape layouts, two of each. The four Two-Room layouts are not shown. Each panel illustrates one start--goal route, with the object carried along the reference path and the paths of robot $i$ (blue) and robot $j$ (red) shown from start (yellow) to goal (green). All layouts are included in the Appendix.}
  \label{fig:layouts}
  \vspace{-15pt}
\end{figure}

\begin{table*}[!t]
  \centering
  \caption{Full-route collaborative carrying across scene layouts.
  SR: full-route success rate; Smooth.: smoothness, the ratio of the executed path over reference path over successful routes, lower is smoother.
  Normal / Turned: the team starts facing the route direction / turned around.
  Teacher $P_T$ uses privileged state and is reported as an upper bound;
  the student $P_S$ uses only egocentric LiDAR, onboard estimates, partner messages and the goal.
  With our low-level controller, the teacher is evaluated on two routes per layout and the student on all 500 validation routes.
  Dark and light grey cells mark the best and second-best value in each column; our results are in bold.}
  \label{tab:main}
  \setlength{\tabcolsep}{4pt}
  \resizebox{\textwidth}{!}{%
  \begin{tabular}{llcccccccccccc}
    \toprule
    \multirow{2}{*}{Low level} & \multirow{2}{*}{High level}
      & \multicolumn{2}{c}{Two-Room}
      & \multicolumn{2}{c}{U-Shape}
      & \multicolumn{2}{c}{L-Shape}
      & \multicolumn{2}{c}{C-Shape}
      & \multicolumn{4}{c}{Overall} \\
    \cmidrule(lr){3-4}\cmidrule(lr){5-6}\cmidrule(lr){7-8}\cmidrule(lr){9-10}\cmidrule(lr){11-14}
    & & SR$\uparrow$ & Smooth.$\downarrow$
      & SR$\uparrow$ & Smooth.$\downarrow$
      & SR$\uparrow$ & Smooth.$\downarrow$
      & SR$\uparrow$ & Smooth.$\downarrow$
      & Normal$\uparrow$ & Turned$\uparrow$ & SR$\uparrow$ & Smooth.$\downarrow$ \\
    \midrule
    \multirow{2}{*}{AMO~\cite{li2025amo}}
      & Teacher $P_T$ (privileged) & 55\% & 1.87 & 40\% & 1.94 & 55\% & 1.69 & 70\% & 1.72 & 70\% & 40\% & 58\% & 1.81 \\
      & Student $P_S$ & 45\% & 1.86 & 32\% & 2.12 & 49\% & 1.89 & 67\% & 1.77 & 64\% & 28\% & 51\% & 1.91 \\
    \midrule
    \multirow{2}{*}{Ours (WBC)}
      & Teacher $P_T$ (privileged) & \best{100\%} & \secondbest{1.12} & \best{100\%} & \secondbest{1.17} & \best{100\%} & \secondbest{1.04} & \secondbest{75\%} & \secondbest{1.03} & \secondbest{90\%} & \best{100\%} & \best{95\%} & \secondbest{1.09} \\
      & \ours{Student $P_S$ (Ours)} & \secondbest{\ours{96.5\%}} & \best{\ours{0.99}} & \secondbest{\ours{92.0\%}} & \best{\ours{1.00}} & \secondbest{\ours{83.0\%}} & \best{\ours{1.01}} & \best{\ours{81.0\%}} & \best{\ours{0.99}} & \best{\ours{94.8\%}} & \secondbest{\ours{84.8\%}} & \secondbest{\ours{89.8\%}} & \best{\ours{0.99}} \\
    \bottomrule
  \end{tabular}}
\end{table*}

\subsection{Experimental Setup}
\label{sec:setup}

\noindent\textbf{Simulation environments.}
All policies are trained and evaluated in Isaac Lab with two Unitree G1 humanoids that jointly carry a box of $1.25 \times 0.195 \times 0.095$\,m with varying masses randomized across episodes (up to 6.0\,kg, e.g., 4.5--6.0\,kg in evaluation).
Each robot perceives the scene with a simulated Livox MID-360 LiDAR that reproduces the real mounting pose, the non-repetitive scan pattern, and occlusion by the robot's own body, the partner and the carried object.
Scenes are assembled from rooms connected by 0.9\,m doors and 1.5\,m corridors, with clutter placed along the walls.
We use ten layouts in four families: Two-Room (four layouts that differ in the lateral offset between the two doors), U-Shape, L-Shape and C-Shape (two layouts each, \cref{fig:layouts}).
All ten layouts are used for both training and evaluation. For training, each layout provides 10 start and 10 goal positions with two starting headings, giving 200 routes per layout and 2{,}000 routes in total.

\noindent\textbf{Tasks and metrics.}
Each episode starts with the team holding the object in one room, and the goal is an object pose in another room.
No map or reference path is given to the student at test time.
For every layout we evaluate 25 start--goal pairs (5 starts $\times$ 5 goals) with the team facing the route direction (Normal) and the same 25 with the team turned around (Turned), 50 routes per layout and 500 routes in total.
An episode succeeds if the object reaches the goal within the time limit without a wall collision, an object drop or a formation break.
We report the success rate (SR) and the smoothness of the carried object, measured as the ratio of the executed path over reference path over successful routes, and lower values mean smoother carrying.

\noindent\textbf{Baselines.}
To our knowledge, no prior work performs two-humanoid co-carrying through multi-room layouts from egocentric sensing alone, so we compare against the following.
(i) \emph{Low-level controller}: we replace our low-level controller with AMO~\cite{li2025amo} and train the mid and high levels on top of it with the same pipeline.
(ii) \emph{Privileged teacher} $P_T$: it observes ground-truth states and the reference path, and serves as an upper bound for the student $P_S$.
(iii) Variants that remove individual components, in \cref{sec:ablation}.

\noindent\textbf{Comparison with prior systems.}
\cref{tab:prior_work} compares EgoCo with prior object-transport systems that are trained with two or more robot agents, regardless of how many robots are deployed in the demonstration.
\emph{Large obj.} means that the object is carried jointly.
\emph{MoCap-free} means that no motion capture or external tracking is used at deployment; simulation-only methods rely on ground-truth states and are marked accordingly.
\emph{Map-free} means that the system reaches a goal without a prior map, a given reference path, or an externally commanded object motion.
\emph{Ego.} denotes onboard exteroceptive perception (LiDAR or camera), \emph{Dec.} decentralized execution, and \emph{Real} real-robot deployment; \nmark{} marks properties that are not reported.
EgoCo is the only system that satisfies all of them.

\subsection{Main Results}
\label{sec:main_results}

\cref{tab:main} reports full-route success and smoothness for every layout family and starting heading.
Our carry-aware low-level controller raises the success of the privileged teacher from 58\% with AMO to 95\%, and the student reaches 89.8\% compared with 51\% on AMO.
With AMO, both policies succeed far less often when the team starts turned around (teacher 70\% to 40\%, student 64\% to 28\%), since the team first has to turn the object around inside the start room before it can head for the door, and the U-Shape layouts are the hardest (teacher 40\%, student 32\%).
With our controller the teacher completes the turned-around routes as well, which indicates that a large part of these failures comes from the low level rather than from planning.
The student even exceeds the teacher on the C-Shape layouts and on Normal starts, and its paths are as long as the reference (0.99).
The remaining gap to the teacher comes mostly from turned-around starts (84.8\% vs.\ 100\%) and reflects the cost of replacing the privileged state and the reference path with egocentric LiDAR and onboard estimates.
Zero-shot generalization to 7 unseen multi-room layouts, with results and rollouts, is reported in the Appendix.

\begin{figure}[t]
  \centering
  \includegraphics[width=\linewidth]{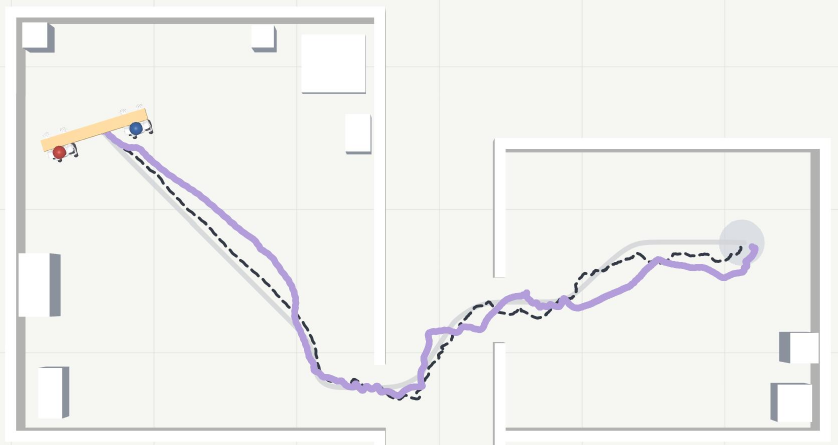}
  \caption{\textbf{Example route.} Reference path (grey), teacher $P_T$ (dashed) and student $P_S$ (purple) in a Two-Room layout.}
  \vspace{-2mm}
  \label{fig:traj}
\end{figure}

\begin{table}[t]
  \centering
  \caption{Ablations.
  (a) High level, full-route carrying in the Two-Room layouts (80 routes, both starting headings); both students use the same 5\,h training budget, and the open-loop replay follows the planned (privileged) reference path.
  (b) Mid level (KinCo-RL), flat-ground goal-pose carrying; every variant is trained from scratch for 200 PPO iterations with the same seed and differs from the full method in one component.
  SR over 200 goal poses.
  Form.\ err.: mean deviation from the initial formation over the single-goal episodes (cm); Hand-off: single-goal episodes that end with a hand off the object (\%); the object itself fell in none of the episodes.
  Dark and light grey cells mark the best and second-best value in each column; our results are in bold.}
  \vspace{-2mm}
  \label{tab:ablation}
  \setlength{\tabcolsep}{4pt}
  \resizebox{\columnwidth}{!}{\begin{tabular}{p{6cm}cc}
    \multicolumn{3}{l}{\textit{(a) High level}} \\
    \toprule
    Variant & SR (\%)$\uparrow$ & Smooth.$\downarrow$ \\
    \midrule
    Open-loop reference replay           & \secondbest{27.5} & \secondbest{1.32} \\
    w/o teacher reference (goal-only)    & 0                 & -- \\
    \ours{Full (Ours)}                   & \best{\ours{100.0}} & \best{\ours{1.00}} \\
    \bottomrule
  \end{tabular}}

  \vspace{2mm}
  \resizebox{\columnwidth}{!}{\begin{tabular}{lccc}
    \multicolumn{4}{l}{\textit{(b) Mid level (KinCo-RL)}} \\
    \toprule
    Variant & SR (\%)$\uparrow$ & Form.\ err.$\downarrow$ & Hand-off (\%)$\downarrow$ \\
    \midrule
    w/o physics prior (direct RL)     & 2.5  & \secondbest{2.19} & 34.5 \\
    w/o consensus                     & 66.0 & 3.34 & 22.0 \\
    w/o formation feedback            & 54.0 & 4.08 & \secondbest{12.0} \\
    w/o constrained optimization      & 70.0 & 2.66 & 19.5 \\
    w/o potential shaping             & 71.0 & 2.55 & 18.5 \\
    w/o self-perception auxiliary     & \secondbest{71.5} & 2.62 & 15.0 \\
    w/o mirror symmetry               & 70.5 & 2.56 & 16.0 \\
    \ours{Full KinCo-RL (Ours)}       & \best{\ours{83.0}} & \best{\ours{2.01}} & \best{\ours{0.5}} \\
    \bottomrule
  \end{tabular}}
  \vspace{-2mm}
\end{table}

\subsection{Ablation Studies}
\label{sec:ablation}

\noindent\textbf{High level.}
\emph{Open-loop reference replay} sends the reference path directly to the mid level and succeeds on only 27.5\% of the routes, since without perception feedback the tracking errors of the lower levels accumulate along the route.
\emph{w/o teacher reference} trains the student with RL from the goal only, without distillation, and completes no route within the same training budget, showing that distillation from the teacher makes the high level learnable.

\noindent\textbf{Mid level (KinCo-RL).}
We remove one component of KinCo-RL at a time and evaluate flat-ground goal-pose carrying.
\emph{w/o mirror symmetry} gives the far-side robot unmirrored observations and actions plus a side flag that tells the shared actor which robot it is.
Removing the physics prior, so that the policy outputs the robot velocities directly, makes training fail (2.5\% SR, 34.5\% hand-off), which confirms that acting on the object through the kinematic layer is the key to learning coordination.
Without consensus the formation error rises from 2.01 to 3.34\,cm and hand-offs rise to 22.0\%, and without formation feedback the success rate drops to 54.0\% and the formation error is the largest (4.08\,cm).
Removing any other component lowers the success rate to between 70.0\% and 71.5\% and raises the formation error and the hand-off rate.
The full method is best on all three metrics (83.0\%, 2.01\,cm, 0.5\%).

\subsection{Real-World Deployment}
\label{sec:real}

We deploy EgoCo on two Unitree G1 humanoids without motion capture or a prior map (\cref{fig:teaser}), testing objects of varying weights up to nearly 6\,kg to match the simulation range.
Each robot uses only its own head-mounted MID-360 LiDAR, LiDAR-inertial odometry and partner messages.
Videos and hardware setup are in the Appendix.
\section{Conclusion}
\label{sec:conclusion}

We presented \sname, a hierarchical framework that connects onboard egocentric perception with object-centric coordination for autonomous collaborative carrying. A situation-centric planner selects object waypoints, Kinematic-Consensus RL derives compatible robot commands from shared object-motion proposals, and a carry-aware controller maintains balance and stable load support. Real-world deployment on Unitree G1 humanoids succeeds without external tracking or prior maps.

{
    \small
    \bibliographystyle{ieeenat_fullname}
    \bibliography{main}
}

\clearpage
\maketitlesupplementary
\appendix

\renewcommand{\thefigure}{S\arabic{figure}}
\renewcommand{\thetable}{S\arabic{table}}
\setcounter{figure}{0}
\setcounter{table}{0}

\makeatletter
\setlength{\@fptop}{0pt}
\setlength{\@fpsep}{12pt plus 2pt}
\setlength{\@fpbot}{0pt plus 1fil}
\setlength{\@dblfptop}{0pt}
\setlength{\@dblfpsep}{12pt plus 2pt}
\setlength{\@dblfpbot}{0pt plus 1fil}
\makeatother
\renewcommand{\topfraction}{0.95}
\renewcommand{\bottomfraction}{0.8}
\renewcommand{\textfraction}{0.05}
\renewcommand{\floatpagefraction}{0.85}
\renewcommand{\dbltopfraction}{0.95}
\renewcommand{\dblfloatpagefraction}{0.85}
\setcounter{topnumber}{4}
\setcounter{bottomnumber}{2}
\setcounter{totalnumber}{6}
\setcounter{dbltopnumber}{4}
\setlength{\textfloatsep}{10pt plus 2pt minus 2pt}
\setlength{\dbltextfloatsep}{10pt plus 2pt minus 2pt}
\setlength{\floatsep}{8pt plus 2pt minus 2pt}
\setlength{\dblfloatsep}{8pt plus 2pt minus 2pt}
\renewcommand{\FloatBarrier}{}

\begin{figure*}[!b]
  \centering
  \includegraphics[width=\textwidth]{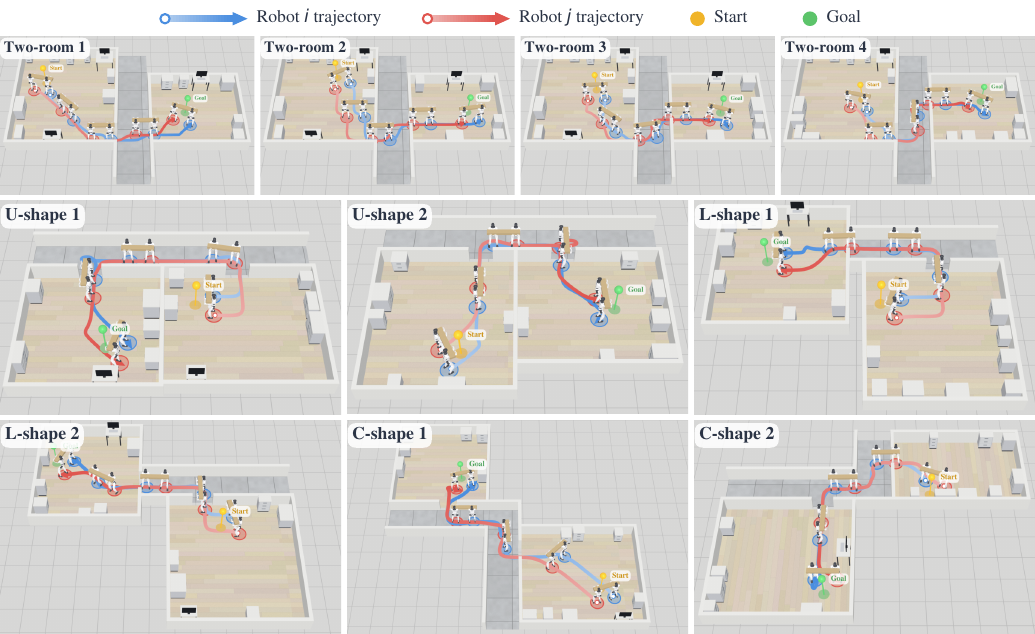}
  \caption{\textbf{The ten training scenes.} Each panel shows one route from start (yellow) to goal (green) with the
  object carried along the reference path and the paths of robot $i$ (blue) and robot $j$ (red). The carries are
  illustrations, not logged rollouts.}
  \label{fig:supp_scenes}
\end{figure*}

\section*{Overview}
This supplementary material gives more detail on the scenes, the training and the evaluation of \sname, and adds
results that do not fit in the main paper.

\section{Scenes and Routes}
\label{sec:supp_scenes}

All layouts are indoor scenes made of rooms, corridors and doors. A route is a start pose and a goal pose of the
object, and a reference route is planned between them. Training and the validation in \cref{tab:main} use the same
ten layouts, and layouts never seen in training are covered in \cref{sec:supp_unseen}.

\subsection{Training scenes}
Training uses ten layouts from four families. There are four Two-Room layouts, which differ in the lateral offset
between the two doors (0.3, 0.9, 1.2 and 2.1\,m), and two layouts each of U-Shape, L-Shape and C-Shape.
Doors are 0.9\,m wide and corridors are 1.5\,m wide.
\cref{fig:supp_scenes} shows all ten training scenes with one example carry along a reference route in each.
The Two-Room layouts require passing two doors in a row, and the other three families add corners in narrow corridors
where the team has to turn while it carries the object.

\subsection{Routes}
\begin{figure*}[!t]
  \centering
  \includegraphics[width=\textwidth]{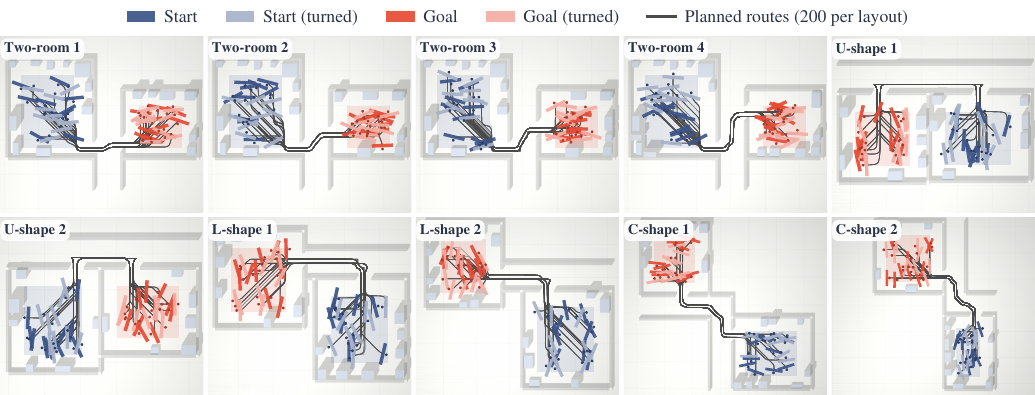}
  \caption{\textbf{Start and goal poses of all routes.} Each panel shows one layout with the 20 start (blue) and 20 goal (red)
  object poses, dark for Normal and light for Turned, and a dot marks the side of the carriers. The shaded areas are
  the start and goal regions and the grey lines are the 200 planned routes. Each start is paired with every goal of
  the same heading, which gives 200 routes per layout and 2{,}000 routes in total. Two-room 1 to 4 differ in the
  lateral offset of the second door (0.3, 0.9, 1.2 and 2.1\,m).}
  \label{fig:supp_startgoal}
\end{figure*}

Each layout has 20 start poses and 20 goal poses. Half of them have the carriers facing the route direction (Normal)
and the other half have the carriers turned round (Turned). Every start is paired with every goal of the same
heading, which gives $10 \times 10 \times 2 = 200$ routes per layout and 2{,}000 routes in total.
The 500 validation routes in \cref{tab:main} use the same ten layouts with 5 starts and 5 goals per heading.
Reference routes are planned with Dijkstra's algorithm on a grid over the object pose $(x, y, \psi)$. The planner
checks the footprint of the object and both carriers for collision, and the step cost grows near walls.
\cref{fig:supp_startgoal} shows the start and goal poses and the planned routes of every layout.

\begin{figure*}[!t]
  \centering
  \includegraphics[width=\textwidth]{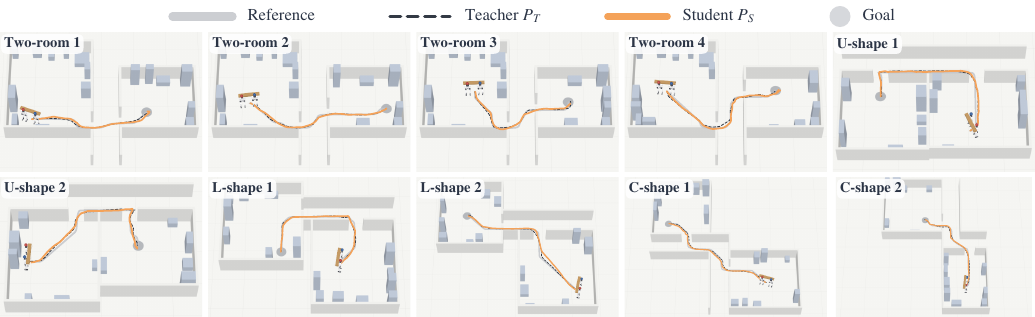}
  \caption{\textbf{Example routes in all ten scenes.} One route per scene seen from the top, with the reference route
  (grey), the teacher $\PT$ (dashed) and the student $\PS$ (orange). Where the two policies coincide, the teacher's dashed
  line lies under the student's.}
  \label{fig:supp_routes}
\end{figure*}

In \cref{fig:supp_routes} the teacher $\PT$ and the student $\PS$ reach the goal in every training scene, and their
paths nearly coincide.

\newpage

\section{Generalization to Unseen Scenes}
\label{sec:supp_unseen}

\begin{figure}[!tb]
  \centering
  \includegraphics[width=\linewidth]{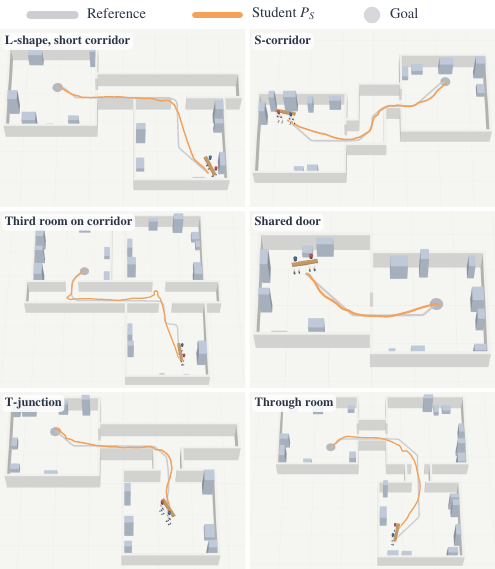}
  \caption{Unseen scenes and example rollouts. One successful rollout of the student $\PS$ in each of six unseen layouts picked as examples,
  with the robots and the object at the start. The grey reference is shown for comparison only.
  The student policy does not receive this reference.}
  \label{fig:supp_unseen}
\end{figure}

The student is evaluated without further training on seven layouts that are not used in training
(\cref{tab:supp_unseen} and \cref{fig:supp_unseen}). The layouts cover many kinds of scenes, such as an L-Shape with a
short corridor, two adjacent rooms joined by one door without a corridor, a Two-Room layout with a new door offset, a
corridor with two corners in the shape of an S, a T junction, a layout with narrower doors and corridors, and a
corridor with a third room off it. Each layout arranges rooms, corridors, doors and clutter boxes in a way that never appears in
training. The layouts differ in shape, in the number of rooms, doors and corners and in the width of the passages, and
some of them have doors and corridors narrower than in any training scene.

In the selected scenes, the walls are a 0.15\,m band around the free space. Each room has six to eight clutter boxes
along its walls, with sides of 0.3 to 0.9\,m, a height of 0.45, 1.2 or 1.8\,m and a distance of at least 2.2\,m from
any door. Doors are 0.9\,m wide and corridors are 1.5\,m wide, except in the layout with 0.8\,m doors and a 1.2\,m
corridor. The Two-Room layout has a door offset of 1.6\,m, and the start and goal rooms are 5.2\,m $\times$ 5.2\,m.
Starts and goals lie in the first and the last room, at least 0.9\,m from its walls. The routes are planned with the
same planner as the training routes, with 5 starts and 5 goals for each of Normal and Turned, which gives 50 routes
per layout.

In \cref{tab:supp_unseen}, SR is the share of routes that end with the object at the goal without a fall, a drop or a
formation break, and brief wall contact of at most 1\,s and 3\,cm is allowed. The column Smooth.\ gives the executed
path length divided by the reference path length on successful routes, so 1.00 means as long as the planned route.

\begin{table}[H] %
  \centering
  \caption{Success on unseen scenes without further training.}
  \label{tab:supp_unseen}
  \setlength{\tabcolsep}{3pt}
  \resizebox{\linewidth}{!}{%
  \begin{tabular}{lcc}
    \toprule
    Unseen Scenes & Ours SR$\uparrow$ & Smooth.$\downarrow$ \\
    \midrule
    L-Shape, short corridor                        & 94.0\% & 1.00 \\
    Adjacent rooms, shared door                    & 88.0\% & 1.06 \\
    Two-Room, offset 1.6\,m, $5.2 \times 5.2$\,m rooms & 52.0\% & 1.07 \\
    S corridor (two corners)                       & 50.0\% & 0.97 \\
    T junction                                     & 44.0\% & 1.00 \\
    Door 0.8\,m, corridor 1.2\,m                   & 40.0\% & 1.00 \\
    Third room on the corridor                     & 36.0\% & 1.15 \\
    \bottomrule
  \end{tabular}}
\end{table}

\section{Comparison with Prior Methods}
\label{sec:supp_prior}

Methods that need motion capture or a prescribed path are given ground truth state and the reference path, which
favors them. At the time of writing, only HALO~\cite{zhang2026halo} has released code, in a repository it shares with
SAGE~\cite{li2026sage}. No code is public for C2C~\cite{zhang2026c2c}, Pandit~\etal~\cite{pandit2026multihumanoid} or
CoCarry~\cite{lin2026cocarry}, so we reimplement them from their papers. All methods use our ten layouts, 2{,}000
training routes and 500 validation routes, scored with the strict criterion of \cref{tab:main}.
\emph{Porting.} All baselines run on the G1 with the whole body controller released with HALO.
\emph{HALO.} We train the released implementation from scratch with its reward, observation and hyperparameters. With
the released recipe on its own scene, our port succeeds in 93.3\,\% of the episodes, while 78.7\,\% is reported
in~\cite{li2026sage}.
\emph{C2C.} As in the paper, the actor outputs a residual on a nominal command that follows the reference, and the
reference replaces its VLM path proposer.
\emph{Pandit~\etal}\ Our reimplementation without the paper's staged curriculum did not learn accurate tracking, so we
report an upper bound in which each robot follows the object command exactly.
\emph{CoCarry.} The object reference is retargeted to both carriers and tracked by the shared controller without
learning.
CooHOI~\cite{gao2024coohoi} and TeamHOI~\cite{lionar2026teamhoi} are not included, since both are shown only in
simulation and neither navigates a route between rooms.

\subsection{Results in our scenes}
\cref{tab:supp_prior} reports the success over the full route on our 500 validation routes.

\begin{table*}[!t]
  \centering
  \caption{Prior methods on our routes (500 validation routes, strict criterion of \cref{tab:main}). Wall contact uses the 2\,cm margin of \cref{tab:main}. Hand-off is the share of time in which a carrier's hands do not touch the object. Time is the mean time to reach the goal over the successful routes. $^\dagger$Upper bound of the method's
  control abstraction (ideal command tracking). $^\ddagger$Carries our box in our formation side by side on our routes, and the
  other baselines carry a 0.40\,m wide board at its two ends.}
  \label{tab:supp_prior}
  \setlength{\tabcolsep}{4pt}
  \resizebox{\textwidth}{!}{%
  \begin{tabular}{llccccccc}
    \toprule
    Method & Inputs at test time & Two-Room & U & L & C & Overall SR$\uparrow$ & Hand-off (\%)$\downarrow$ & Time (s)$\downarrow$ \\
    \midrule
    CoCarry$^\ddagger$~\cite{lin2026cocarry}    & GT state + reference & \secondbest{70.5\%} & \secondbest{54.0\%} & \secondbest{68.0\%} & \secondbest{61.0\%} & \secondbest{64.8\%} & \secondbest{0.1\%} & 128.1 \\
    Pandit~\etal$^{\dagger\ddagger}$~\cite{pandit2026multihumanoid} & GT state + path & 31.5\% & 0.0\% & 22.0\% & 5.0\% & 18.0\% & 0.2\% & 110.4 \\
    C2C~\cite{zhang2026c2c}          & GT state + path & 4.0\% & 0.0\% & 12.0\% & 0.0\% & 4.0\% & 0.2\% & \secondbest{67.3} \\
    HALO~\cite{zhang2026halo}        & GT state + path & 28.5\% & 2.0\% & 26.0\% & 12.0\% & 19.4\% & 5.9\% & 111.6 \\
    \midrule
    \ours{\sname\ (Ours)} & \ours{Onboard only} & \best{\ours{96.5\%}} & \best{\ours{92.0\%}} & \best{\ours{83.0\%}} & \best{\ours{81.0\%}} & \best{\ours{89.8\%}} & \best{\ours{0.0\%}} & \best{\ours{53.0}} \\
    \bottomrule
  \end{tabular}}
\end{table*}

The baselines fail mostly by collisions and drops. C2C brings the object to the goal in 82\,\% of the routes but
touches a wall in 96\,\% of them, and the upper bound of Pandit~\etal\ touches a wall in 72\,\%, because following a
path does not keep the carriers clear of door frames. HALO drops or tilts the board at the doors. CoCarry rarely
touches a wall (5\,\%) but often lets the box slide off the palms or tilt.
\emph{Efficiency.} A decision of \sname\ takes 2.7\,ms on one CPU thread, against 14\,ms for HALO on the same
machine, and all baselines also need a planned path on a full map.

\subsection{Failure cases}
\begin{figure*}[!t]
  \centering
  \includegraphics[width=0.97\textwidth]{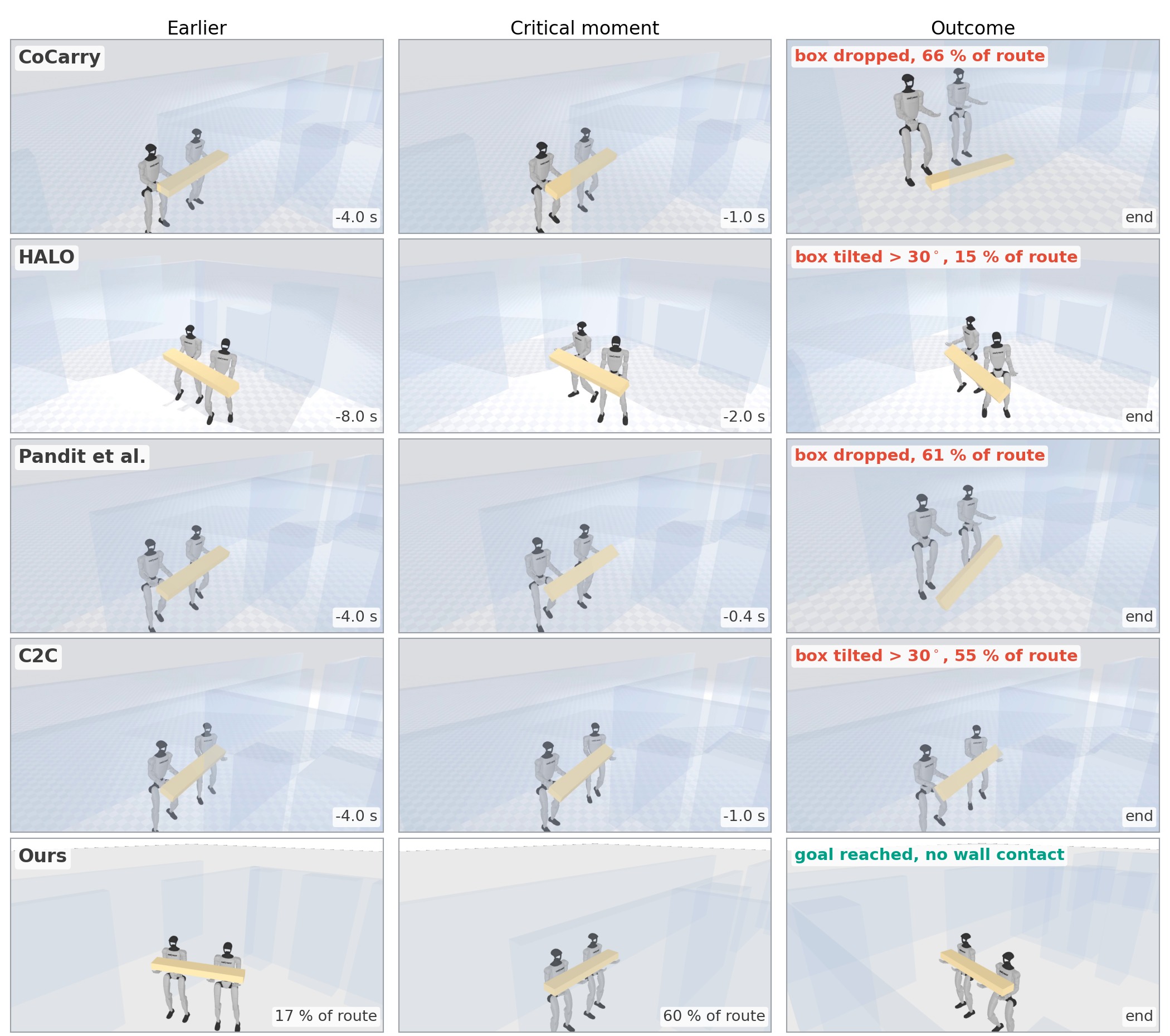}
  \caption{Prior methods and \sname\ carrying our box on the same U-Shape validation route, side view with translucent walls.
  Each row shows an earlier moment, the critical moment and the outcome, and baseline times are relative to the end of the episode.
  CoCarry and Pandit~\etal\ run in the setting of \cref{tab:supp_prior}.}
  \label{fig:supp_failures}
\end{figure*}

\cref{fig:supp_failures} shows typical failures of the prior methods and our rollout on one U-Shape validation route,
seen from the side. HALO tilts the object by more than $30^\circ$ early on, at 15\,\% of the route, and C2C does the same
at 55\,\%. Pandit~\etal\ and CoCarry get further but drop the box at 61\,\% and 66\,\% of the route. \sname\ carries
the box on the palms of both robots all the way to the goal and stays at least 10\,cm away from every wall.

\section{Heterogeneous Agent MARL vs.\ Kinematic Consensus}
\label{sec:supp_marl}

We compare KinCo-RL with multiagent optimizers, including the heterogeneous agent method HAPPO, on the single goal
task of \cref{tab:ablation}(b) in the main paper. All methods use the same observations, low level controller and
training budget. ``Direct'' means each robot outputs its own body velocity.

\begin{table}[!tb]
  \centering
  \caption{Multiagent optimizers vs.\ the action space of kinematic consensus. One training seed per method. SR and
  Hand-off in \%, formation error in cm, and Samples is the number of samples needed to reach 60\,\% SR.}
  \label{tab:supp_marl}
  \setlength{\tabcolsep}{4pt}
  \resizebox{\linewidth}{!}{%
  \begin{tabular}{llcccc}
    \toprule
    Optimizer & Action & SR$\uparrow$ & Form.\ err.$\downarrow$ & Hand-off$\downarrow$ & Samples$\downarrow$ \\
    \midrule
    IPPO  & Direct & 11.0 & 3.25 & 4.0 & $>$10.2M \\
    MAPPO & Direct & 8.5 & 3.49 & \secondbest{1.5} & $>$10.2M \\
    HAPPO & Direct & 7.5 & 2.92 & 3.5 & $>$10.2M \\
    \midrule
    HAPPO & KinCo & \secondbest{81.5} & \secondbest{2.34} & \secondbest{1.5} & \secondbest{$\le$2.6M} \\
    \ours{Ours} & \ours{KinCo} & \best{\ours{83.0}} & \best{\ours{2.01}} & \best{\ours{0.5}} & \best{\ours{$\le$0.5M}} \\
    \bottomrule
  \end{tabular}}
\end{table}

In KinCo-RL the observation of the robot on one side of the object is mirrored to the other side and its action is
mirrored back, so both robots solve one canonical problem with one shared actor. The agents are identical by
construction, and the sequential update per agent in HAPPO, which is designed for agents with different roles whose
simultaneous updates interfere, has no heterogeneity left to exploit. With direct actions the robots must in addition
learn the relation between their body velocities that keeps the object rigid. In the KinCo action space this relation
is given by \cref{eq:kin_v,eq:kin_w}, and only the object motion is learned.
The action space decides the result, not the optimizer. With direct actions none of the three optimizers learns the
task. All of them stay at or below 11\,\% success and none reaches 60\,\% within 10.2M samples. In the KinCo action
space HAPPO comes close to our shared actor but stays slightly lower in success (81.5\,\% vs.\ 83.0\,\%), keeps a larger
formation error (2.34 vs.\ 2.01\,cm), loses hand contact more often (1.5 vs.\ 0.5\,\%), and needs up to 2.6M samples to
reach 60\,\% success instead of 0.5M. When both robots solve one canonical problem, the sequential update of HAPPO adds
samples without adding success.

\section{Perception Input}
\label{sec:supp_perception}

\begin{figure*}[!t]
  \centering
  \includegraphics[width=\textwidth]{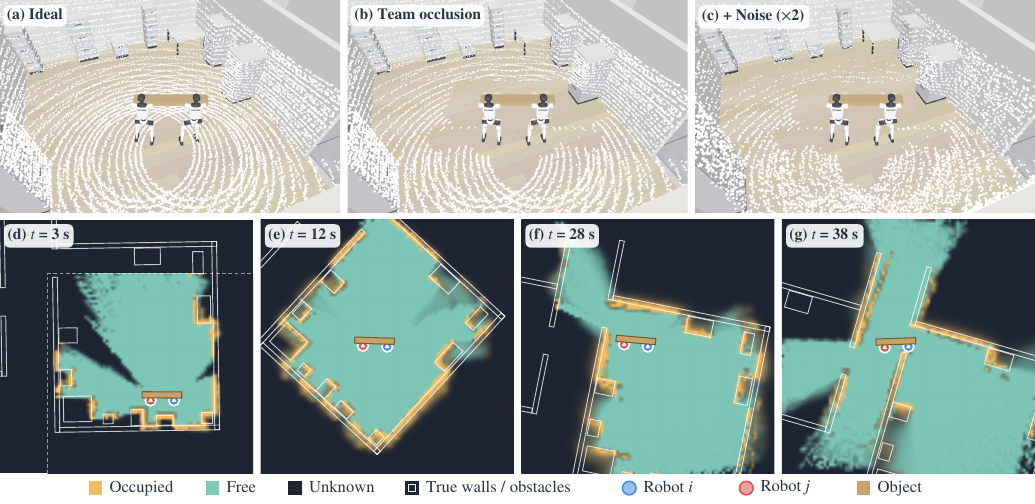}
    \caption{\textbf{LiDAR frames and the student's accumulated input.} Top row, the same simulated MID-360 frame (a)
  without occlusion by the team, (b) with the Livox scan pattern and occlusion by the robots and the object, and (c)
  with the training error model added, magnified $\times 2$. Bottom row, the occupied, free and unknown cells of the
  input of robot~$i$ at four times of one run. White outlines are the true walls and obstacles and are not part of the
  input.}
  \label{fig:supp_lidar}
\end{figure*}

\cref{fig:supp_lidar} shows one LiDAR frame under increasingly realistic sensor models, and the input that the student
accumulates from such frames along one run in the same scene. The training error model has a levelling error
$\mathcal{U}(-1^\circ, 1^\circ)$ in roll and pitch per episode, IMU jitter $\mathcal{N}(0, 0.2^\circ)$ per frame, a
height error $\mathcal{U}(-3, 3)$\,cm per episode, a drop of $\mathcal{U}(0, 15\,\%)$ of the returns per frame and
2\,cm range noise.

\section{Multichannel Accumulated Occupancy with Decay}
\label{sec:supp_localmap}

A single LiDAR frame misses walls and door frames that are hidden by the partner or the object, or that lie outside
the field of view of the sensor. The student therefore receives an occupancy grid that accumulates the frames of both
robots over the last seconds.

\noindent\textbf{Representation.} The grid has three channels (occupied, free and unknown) and covers
8\,m\,$\times$\,8\,m around the robot at $96 \times 96$ cells, in the robot's own heading frame. Free cells come from
casting each LiDAR ray from the sensor to its return. Only static returns are written, and the object and the robots
stop the rays but are not stored as obstacles.

\noindent\textbf{Update.} At every decision, every 0.5\,s, the previous grid is moved by the robot's estimated motion,
multiplied by a decay factor of 0.98 and combined with the current frames. The partner's frame is placed with the
partner pose received over the radio, so no ground truth pose is used. Cells that the current frame sees as free clear
old occupied cells, and the grid is cleared at the start of every episode.

\noindent\textbf{Results.} \cref{tab:supp_perception} removes each part of the input at test time from the final
student. All rows use the same trained model on 60 held out routes of the U-Shape layouts with the middle door at
4.5\,m. SR allows brief wall grazes of at most 1\,s and 3\,cm, Strict SR counts any approach closer than 2\,cm to a
wall as a failure, and Near wall is the share of successful routes that come closer than 5\,cm to a wall. A route not
finished after 375 decisions counts as a failure. Accumulation matters most. With the current frame only, strict success falls from 88.3\,\% to 73.3\,\%, and
the share of successful routes that come within 5\,cm of a wall rises from 18.2\,\% to 26.4\,\%. Without decay the
success stays almost the same, but the team passes close to walls more often (27.8\,\%), likely because outdated cells
stay in the grid. Without the partner's scan, strict success drops by a few points.
In a controlled comparison of fine tuning on the unseen U-Shape layouts (same teacher and budget, both students
starting from a model trained on the ten training layouts), the student trained with multichannel accumulation
reaches 68.3\,\% success over the full route vs.\ 56.7\,\% for a student with a single
frame, with half the wall contacts during training (10.1\,\% vs.\ 18.7\,\% of the episodes).

\begin{table}[!tb]
  \centering
    \caption{Ablation of the final student's input at test time on 60 held out U-Shape routes.}
  \label{tab:supp_perception}
  \setlength{\tabcolsep}{4pt}
  \resizebox{\linewidth}{!}{%
  \begin{tabular}{lccc}
    \toprule
    Input (test time) & SR (\%)$\uparrow$ & Strict SR (\%)$\uparrow$ & Near wall (\%)$\downarrow$ \\
    \midrule
    Multichannel accumulation + decay (Ours)    & \best{\textbf{91.7}} & \best{\textbf{88.3}} & \secondbest{\textbf{18.2}} \\
    \quad w/o accumulation (current frame only) & 88.3 & 73.3 & 26.4 \\
    \quad w/o decay                             & \secondbest{90.0} & \secondbest{87.3} & 27.8 \\
    \quad w/o partner scan                      & \secondbest{90.0} & 83.3 & \best{16.7} \\
    \bottomrule
  \end{tabular}}
\end{table}

\section{Experiments on the Real Robots}
\label{sec:supp_real}

We deploy \sname\ on two Unitree G1 humanoids in two settings. In the first the robots carry the object from one room
to another and back, and in the second they carry it along a U-Shape layout. The object
is a wooden bar of 1.25\,m and about 5 to 6\,kg. No AprilTags, no motion capture, no other privileged information and
no prebuilt map are used. Each robot relies only on its onboard LiDAR, its odometry and the messages of its partner.
The supplementary videos show the runs of both settings in detail.

\section{Reward Design}
\label{sec:supp_reward}
\cref{tab:reward} lists the main reward terms and weights of each level.

\noindent\textbf{Low level.} The controller is rewarded for tracking the commanded base velocity, yaw rate and palm
velocity. Each tracking term is an exponential kernel of the error and is used twice, once with a wide width and once
with a narrow one, so that the reward guides the robot from far away and still rewards precise tracking. Gait and foot
clearance terms shape the stepping, posture and regularization terms keep the motion smooth, and separate standing
terms keep the robot still when the command is zero. A large penalty ends episodes in which the robot falls.

\noindent\textbf{Mid level.} The reward follows the progress of the object towards the goal in position and heading,
gives a bonus on success and a penalty when the object drops or a robot falls. The centring term keeps the object
centred between the hands, and the formation term penalizes a change of the spacing between the robots beyond 5\,cm.
A potential based term rewards the reduction of the object offset, the spacing error and the relative heading of the
robots. Formation, hand support, centring and heading are in addition treated as constraints with fixed budgets, and
their weights are adapted during training by dual ascent instead of being tuned by hand.

\noindent\textbf{Teacher.} The teacher is rewarded for progress along the reference route, measured per metre of the
route, and receives a bonus on success and a penalty on failure. The wall term grows linearly once any part of
the team comes closer than 10\,cm to a wall, the tilt term once the object tilts by more than $10^\circ$, and the
formation term once the spacing changes by more than 5\,cm. A small time penalty favours fast routes. The student
$\PS$ first imitates the teacher by DAgger and is then trained with PPO as described in \cref{sec:student}.

\begin{table}[!tb]
  \centering
  \caption{Main reward terms and weights of the three levels. Regularization and small shaping terms are omitted.}
  \label{tab:reward}
  \footnotesize
  \setlength{\tabcolsep}{3pt}
  \begin{tabular*}{\linewidth}{@{\extracolsep{\fill}}lrlr@{}}
    \toprule
    \multicolumn{4}{@{}l}{\textit{Low level $\piL$}} \\
    Linear velocity tracking & $1.0$ & Yaw rate tracking & $1.5$ \\
    Palm velocity tracking & $0.5$ & Foot clearance & $-6.0$ \\
    Torso orientation & $-2.0$ & Termination & $-200$ \\
    \midrule
    \multicolumn{4}{@{}l}{\textit{Mid level $\piM$}} \\
    Progress in position & $30$ & Progress in heading & $10$ \\
    Success & $50$ & Drop or fall & $-40$ \\
    Centring & $20$ & Formation & $-15$ \\
    Time & $-0.2$ & & \\
    \midrule
    \multicolumn{4}{@{}l}{\textit{Teacher $\PT$}} \\
    Progress (per metre) & $10$ & Time (per 0.5\,s) & $-0.05$ \\
    Success & $50$ & Failure & $-40$ \\
    Wall proximity & $-2.0$ & Formation & $-15$ \\
    \bottomrule
  \end{tabular*}
\end{table}

\section{Evaluation Protocol}
\label{sec:supp_eval}

An episode succeeds if the object reaches the goal within 0.15\,m and $10^\circ$, level within $15^\circ$, and stays
there for 1\,s within the time limit, which is three times the duration of the reference plus 30\,s. It fails on
contact of the object or a robot with a wall or an obstacle (2\,cm margin), on an object drop, a robot fall, loss of
hand contact or the object sliding off the hands, and on a break of the formation.

\section{Additional Baselines and Ablations}
\label{sec:supp_ablations}

\subsection{High level with classical planning}
\cref{tab:supp_high} compares the learned planner with a classical planner, with the same mid and low levels below
both. The classical planner is the planner that produces our reference routes. It plans with Dijkstra's algorithm on
the ground truth map as described in \cref{sec:supp_scenes}, and the team follows this route with ground truth state
and without replanning. This setting differs from the open loop replay in \cref{tab:ablation}(a), which is evaluated on a
separate Two-Room benchmark. Path is the length of the path of the object divided by the length of the reference on
successful routes, and SPL weights each success by the ratio of the reference length to the executed length.
The student reaches 89.8\,\% strict success against 70.2\,\% for the classical planner, although it only uses onboard
LiDAR and estimates. Both drive routes of almost the same length (0.99 vs.\ 1.00), so the gain does not come from
shortcuts. A fixed route cannot react when the mid and low levels drift from it near door frames, while the student
chooses every waypoint from its current view and can correct such drift.

\begin{table}[!tb]
  \centering
  \caption{Both high levels drive the same mid and low levels. The classical planner searches over the SE(2) footprint
  of the object and both robots on the ground truth map. 500 validation routes, strict criterion of \cref{tab:main}.}
  \label{tab:supp_high}
  \setlength{\tabcolsep}{3pt}
  \resizebox{\linewidth}{!}{%
  \begin{tabular}{lcccc}
    \toprule
    High level & Sensing & SR$\uparrow$ & Path$\downarrow$ & SPL$\uparrow$ \\
    \midrule
    Classical planner, GT map (oracle) & GT    & \secondbest{70.2\%} & \secondbest{1.00} & \secondbest{0.70} \\
    \ours{Student $\PS$ (Ours)}        & \ours{LiDAR} & \best{\ours{89.8\%}} & \best{\ours{0.99}} & \best{\ours{0.83}} \\
    \bottomrule
  \end{tabular}}
\end{table}

\section{Implementation Details}
\label{sec:supp_impl}

\noindent\textbf{Training.}
The low level is an MLP (hidden layers of 512, 256 and 128 units) trained with PPO on 4{,}096
environments at 50\,Hz. It tracks the commanded base velocity, yaw rate and arm targets under hand loads of up to
50\,N, pushes on the torso, and randomized foot friction, PD gains and link masses.
The mid level takes an 18 dimensional vector of onboard estimates and its own last action, and outputs the residual on
$(\bm{V}_i, \omega_i, c_i)$. Its critic additionally receives simulator truth. Actor and critic are MLPs with
hidden layers of 256, 256 and 128 and of 512, 256 and 128 units, trained with PPO (learning rate $3 \times 10^{-4}$,
adaptive schedule) on 256 scenes with two robots each for 600 iterations. During its training the object mass (4 to
6\,kg) and the noise on poses and radio messages are randomized, the arm torques receive noise, and random pushes are
applied to the torso. The hands, forearms and torso have fixed friction per part.
The teacher takes privileged state in a frame at the midpoint of the two hand supports (reference points ahead, goal,
robot poses, range rays and wall distances) and outputs a correction of the reference point 0.6\,m ahead. It is an
MLP with two hidden layers of 256 units, trained with PPO ($\gamma = 0.995$ per step of 0.5\,s, $\lambda = 0.95$) on
2{,}048 parallel environments. Reference routes for the teacher are planned as described in \cref{sec:supp_scenes}.
Training episodes start either at the route start or shortly before a route segment chosen by its recent failure rate.
The student takes the accumulated occupancy grid of \cref{sec:supp_localmap} and a vector of onboard estimates, outputs
the waypoint, and consists of a CNN encoder and an MLP. It is first trained by DAgger from the teacher and then with PPO,
with a privileged critic initialized from the teacher.
The LiDAR error model is given in \cref{sec:supp_perception}.

\subsection{Derivations}
\label{sec:supp_derivations}

\noindent\textbf{Kinematic layer.} A point of a rigid body at offset $\bm{r}_i$ from its centre moves with
$\bm{V}^{w} + \omega\,\hat{\bm{z}} \times \bm{r}_i$. Expressed in the frame of robot $i$, this gives the first two terms
of \cref{eq:kin_v}. With $\bm{e} = \bm{p}_{ij} - \bm{p}^0_{ij}$, robot $i$ adds $\tfrac{k_f}{2}\bm{e}$ and robot $j$
adds $-\tfrac{k_f}{2}\bm{e}$, so that, to first order in the relative heading, $\dot{\bm{e}} = -k_f\,\bm{e}$. Likewise
\cref{eq:kin_w} gives $\tfrac{d}{dt}(\psi_j - \psi_i) = -k_\psi\,(\psi_j - \psi_i)$. Errors in spacing
and relative heading decay exponentially, and a constant bias in the estimate of $\bm{p}_{ij}$ cancels in $\bm{e}$.

\noindent\textbf{Load ratio.} With the robots supporting the object at $\mp s/2$ from the midpoint between them and the
centre of mass at distance $d$ towards robot 1, force and moment balance give $f_1 + f_2 = mg$ and
$f_1 - f_2 = 2mg\,d/s$, hence $d = \tfrac{s}{2}(f_1 - f_2)/(f_1 + f_2)$, independent of the mass. In a fixed carrying
posture the arm torque $F_i$ is proportional to the supported force $f_i$ with the same gain for both robots, which
gives \cref{eq:loadratio}. In the implementation the box length $L$ takes the place of $s$, and
$\kappa = 2.8$ is calibrated in simulation. The estimate is low pass filtered with a time constant of 0.5\,s, clamped to
$\pm 0.25$\,m and then refined by a learned estimator over the last ten steps.

\noindent\textbf{Consensus under delay.} If the partner's proposal arrives with age $\tau$, the commands executed by
the two robots differ by at most $\tfrac{1}{2}\rho(\tau_i + \tau_j)$, where $\rho$ bounds the rate of change of a
proposal. The bound does not depend on how far the two proposals differ, since the average removes their
disagreement exactly.

\subsection{Limitations}
The system is evaluated in static scenes on flat ground, with a known object geometry and initial formation. The
consensus step relies on a radio link between the robots, and LiDAR is the only exteroceptive sensor. The method is
formulated and tested for two robots.

\end{document}